\documentclass[letterpaper,10pt,conference]{ieeeconf}
\IEEEoverridecommandlockouts
\usepackage{graphicx}
\usepackage{booktabs}
\usepackage{cite}
\usepackage{url}
\usepackage{balance}
\usepackage{amsmath}

\title{\LARGE \bf
Towards Adaptive Whole-Body Control for Humanoid\\Loco-Manipulation of Coupled Loads
}

\author{Sri~Aditya~Deevi, Guillem Casadesus~Vila, and Grace~X.~Gao%
\thanks{The authors are with the Department of Aeronautics and Astronautics, Stanford University, Stanford, CA 94305, USA.
{\tt\small \{adeevi, guillemc, gracegao\}@stanford.edu}}}

\begin{document}

\maketitle
\thispagestyle{empty}
\pagestyle{empty}

\begin{abstract}
Humanoids sent to disaster sites, remote facilities, or space habitats will need to move equipment and
clear paths. This can mean walking while pushing or pulling an object such as a cart, a trolley, or a
chair. A common design pairs a learned
locomotion policy with a separate upper-body controller, which is convenient as long as the hands
carry nothing. Once the hands close on such an object, the arms stay in a posture the locomotion
policy may never have seen, and the object pushes back with forces that depend on how the robot
moves. We study this coupling in simulation on the Fauna Sprout humanoid, which pulls a wheeled
frame while walking backward. We keep the robot, the policy family, and the frame's geometry fixed and change one
ingredient at a time. A velocity policy that tracks backward commands well with its arms free,
stops walking backward when its arms are held in the grasp pose. Fine-tuning it for the grasp
posture recovers 87\% of the commanded speed. Pulling a 2.5\,kg frame lowers this to 75\%, and a 10\,kg
frame on the same floor stalls the robot. Forces that oppose the hands' motion slow the robot
toward a stall, as the frame does, while randomly directed forces do not slow it. Training with such drag
loads raises the speed with a rigidly grasped 5\,kg frame from 51\% to 85\% of the command,
although the gain depends on how the grasp is modeled. A feedback loop on the velocity command then
restores speed and heading on light frames for every policy. On the rigidly grasped 10\,kg frame that stalled the robot, the loop brings the policies
trained with hand loads to the commanded speed, but the one trained without loads to only 41\% of it.
\end{abstract}

\section{Introduction}
Humanoids sent into disaster zones, industrial plants, or future planetary outposts may need to move
passive equipment as they walk, such as a tool cart or a trolley of samples. They may also need to
clear a path by moving a chair aside.
Unlike a random push, the force such a load applies depends on how the robot itself speeds up, slows
down, and turns. In such settings, a fall or a stall under the load can compromise the task.

Our motivating scenario is a humanoid that walks from one place to another and finds an object blocking its path.
It grips the object with both hands and pulls it out of the way, walking backward.
This maneuver comes down to pulling a load while walking. We study this problem in simulation on
Fauna Sprout \cite{fauna_sprout_2026}, a lightweight humanoid with limited joint torques
and built-in grippers. Our test object is a light wheeled frame with two front wheels and two rear glides.
The robot grips the frame by its two rear posts, as it would a cart or a trolley.

A common controller design treats the legs and the arms separately. A learned locomotion policy drives the
legs from base velocity commands, and the arms follow targets from a separate module, often inverse
kinematics (IK) or a teleoperation interface \cite{lu_mobiletelevision_2025,ben_homie_2025,khanal_duet_2026}.
FALCON calls this design Lower-RL-Upper-IK, with reinforcement learning (RL) for the legs, and notes
its limits for forceful interaction \cite{zhang_falcon_2025}. We adopt the same structure, with velocity
commands for the locomotion policy and IK-derived joint targets holding the grasp. The grasp breaks
this separation in two ways. The arms stay in a
posture the locomotion policy may never have seen in training, and the frame pushes back on the hands,
resisting the robot's motion through the friction of its wheels and rear glides and, as it
accelerates, through its inertia. The policy's actions change the load, the load changes what
the policy observes next, and a policy trained without the object has never experienced this
feedback.

Prior learning-based work supplies several of the needed pieces. HOMIE
trains its locomotion policy under an upper-body pose curriculum \cite{ben_homie_2025}, AMO combines
trajectory optimization with RL to follow arm and torso commands outside its training data
\cite{li_amo_2025}, and Dao \emph{et al.}\ compared biped policies trained with and without attached loads,
including a tethered cart \cite{dao_dynamic_loads_2022}. FALCON, Thor, and HULK train with randomized end-effector forces
\cite{zhang_falcon_2025,li_thor_2025,dang_hulk_2026}. In FALCON and HULK the horizontal component of these forces
opposes the walking direction. All three move real wheeled objects. ForPC adds a residual controller trained with a
simulated cart to a frozen locomotion prior trained under random palm wrenches \cite{zou_forpc_2026}, and humanoid rickshaw
pulling trains a whole-body policy across varied vehicle loads \cite{yang_rickshaw_2026}.

Each of these systems introduces several ingredients at once and is tested on its own robot and object.
ForPC and Dao \emph{et al.}\ come closest to a controlled comparison, each testing a policy with
and without one load-specific addition on a fixed robot and load. As far as we know, no study holds the
robot, policy family, and wheeled object fixed and changes one ingredient at a time, as we do here. We vary the arm posture, the hand load in testing, the hand load in training, and whether a
feedback loop adjusts the velocity command. We also compare hand loads with the frame they replace, at nine settings of mass and glide friction, until the robot stalls. All results are from simulation.

\begin{figure*}[t]
    \centering
    \includegraphics[width=0.74\textwidth]{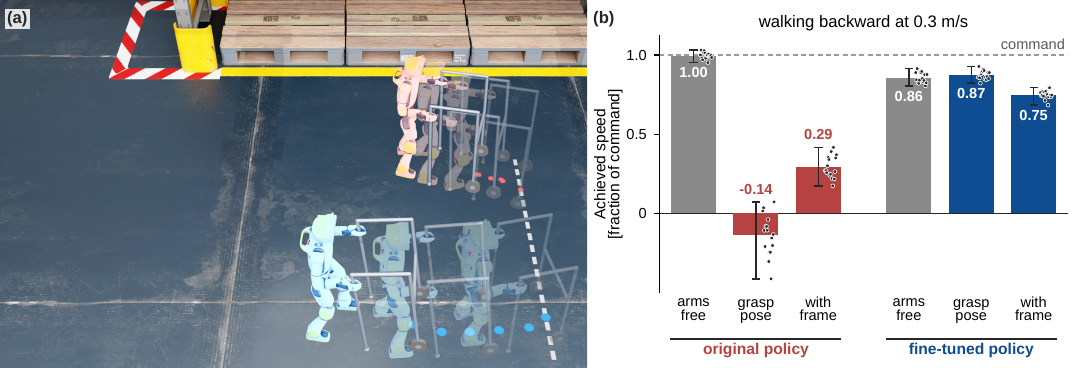}
    \caption{(a) The original (red) and fine-tuned (blue) Sprout policies pulling the wheeled frame backward in a simulated
    warehouse, one representative trial each. In both trials the frame starts at the dashed line, poses are shown every
    2.5\,s, and dots mark the frame's front wheels every second. (b) Achieved backward speed as a fraction of the 0.3\,m/s
    command, with the arms free, held in the grasp pose, and pulling the 2.5\,kg frame (mean and range over 16 trials, which differ only in sensor noise, no falls).}
    \label{fig:main}
\end{figure*}

\section{Findings}
Unless noted, tests command a backward speed of 0.3\,m/s for 10\,s over 16 trials. Speeds are means
over the last 3\,s, as fractions of this command. No reported trial ended in a fall.

\textbf{The held posture alone changes locomotion.} MorphMimic has not been shown on Sprout, so we
retargeted 35 clips of the LAFAN1 motion dataset \cite{harvey_lafan_2020} to Sprout (about 1.6\,h)
and trained a velocity-command policy for Sprout alone with MorphMimic's recipe \cite{yang_morphmimic_2026}. With its arms free, it reaches within 5\% of
commanded forward and backward speeds of 0.3\,m/s. Holding the arms in the frame grasp pose, with no wheeled frame
attached, changes this sharply. Forward commands of 0.05 to 0.30\,m/s
produce 0.50 to 0.72\,m/s. Under a backward command of 0.3\,m/s, the robot instead creeps forward at about 0.04\,m/s (Fig.~\ref{fig:main}b).
We then fine-tuned the policy for about two hours on one NVIDIA RTX 4090 GPU, with arm targets
sampled around the default, grasp, and pulling postures and more low-speed commands. In the grasp
pose, the fine-tuned policy walks backward at 0.87 of the command and forward at 0.79 to 1.08 of each command. With free arms, its backward speed drops to 0.86.

\begin{figure}[t]
    \centering
    \includegraphics[width=3.4in]{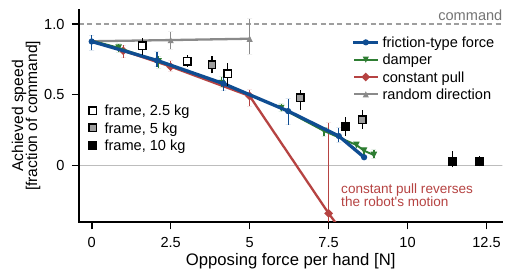}
    \caption{Fine-tuned policy with its arms in the grasp pose, commanded backward at 0.3\,m/s.
    Lines show its speed with forces on both hands and no frame, against the mean opposing force per hand
    (mean and range of 16 trials). Random forces, which barely oppose the motion on average, are placed at their mean size.
    Squares show the frame at three glide frictions per mass, placed at its mean pull per hand.}
    \label{fig:force}
\end{figure}

\textbf{Pulling slows the robot, and a heavy frame stalls it.} Next, we attached a simple
model of the frame (2.5\,kg, fixed front wheels, and rear glides with friction coefficient 0.5 against the floor) through an idealized
rigid grasp. The frame tips back by about 7$^\circ$,
lifting its front wheels, so it slides on its glides. The fine-tuned
policy pulls it at 0.75 of the commanded speed, against 0.29 before
fine-tuning (Fig.~\ref{fig:main}).
The frame's pull on each hand against the walking direction averages about 3\,N, and the robot's heading drifts by a median of
48$^\circ$, up from 15$^\circ$ without the frame. We then varied the frame's mass from 2.5
to 10\,kg and its glide friction from 0.2 to 0.8. Across these nine settings the mean pull grows
from 1.6 to 12.3\,N per hand, and the speed falls from 0.85 to 0.03 (Fig.~\ref{fig:force}). The 10\,kg frame
stalls the robot at glide frictions of 0.5 and 0.8, pulling 11 to 12\,N per hand.

\begin{figure}[t]
    \centering
    \includegraphics[width=3.4in]{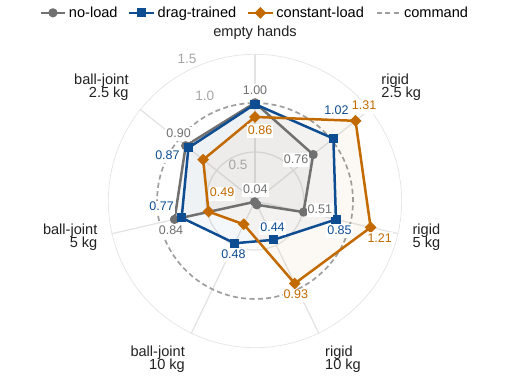}
    \caption{Backward speed of the three training variants as a fraction of the 0.3\,m/s command (distance from the center),
    with empty hands in the grasp pose and with frames under each grasp model, without feedback. Points are means of three seeds.
    Glide friction is 0.5 throughout.}
    \label{fig:train}
\end{figure}

\textbf{The frame acts like a drag on the hands, not like a random push.} Hand forces are a
common substitute for an object in training and testing
\cite{zhang_falcon_2025,li_thor_2025,dang_hulk_2026}. To see which kind behaves like the frame, we
removed the frame and applied forces to both hands of the same policy (Fig.~\ref{fig:force}). Randomly
directed forces averaging up to 5\,N per hand, with a new direction every 1 to 2\,s, do not reduce the mean speed,
because they do not push steadily against the motion. A constant pull against the commanded direction
slows the robot gradually, to 0.49 at 5\,N per hand. This supports FALCON's and HULK's choice to aim training forces against the
walking direction \cite{zhang_falcon_2025,dang_hulk_2026}. At 7.5\,N, however, the robot is on average pulled the opposite way,
which a passive object cannot do, because a frame at rest pushes back only as hard as the robot pulls. Two drag loads, which depend on the hand's motion, avoid this. A damper
pushes back in proportion to the hand's velocity. A friction-type force has a fixed size, points
against the hand's horizontal velocity, and vanishes at rest. Both slow the robot smoothly toward a stall,
as the frame does. For the same force against the walking direction, both drag loads slow the robot more than the frame does
(Fig.~\ref{fig:force}). The frame does more than oppose the motion. Its force on the hands also has sideways and vertical
components and changes over time. To test their effect, we recorded the forces of the 2.5\,kg frame on the hands and replayed
them without the frame. The mean opposing force alone gives 0.66, and the complete recorded forces give 0.71, closer to the
0.75 with the frame.

\textbf{Training with drag loads helps, and the grasp model decides how much.} Starting from the
fine-tuned policy, we compare three variants trained for 3000 iterations each, with three seeds
(Fig.~\ref{fig:train}). The no-load variant sees no hand loads. The drag-trained variant sees drag loads on both hands in 80\% of episodes, drawn anew each time as a damper of up to
40\,N\,s/m or a friction-type force of up to 12\,N. The constant-load variant sees a constant horizontal force of up to
12\,N in a random direction instead. The load's parameters are a privileged
input to the world model and the critics that MorphMimic trains with the policy, never to the policy itself. Glide friction is 0.5 from here on. With the rigid grasp, drag loads raise the pulling speed at every mass and in every
seed, from 0.51 to 0.85 for the 5\,kg frame and from 0.04 to 0.44 for the 10\,kg frame, which stalls the no-load variant.
Without the privileged input, drag training gains about 0.1 less, which is within the spread between its seeds (up to 0.25).

The result depends on the grasp model. With a ball-joint grasp, which lets the frame pivot at the hands,
the no-load variant already pulls the 2.5 and 5\,kg frames at 0.90 and 0.84. Drag loads bring no gain there
and help only at 10\,kg, where they raise the speed from 0.01 to 0.48. Drag loads are the better of the two training loads. The constant-load variant comes closest to the command on the rigid 10\,kg frame (0.93), but overshoots it on lighter rigid frames, by up to 31\% on average, and is slowest on light ball-joint frames.

\begin{figure}[t]
    \centering
    \includegraphics[width=3.4in]{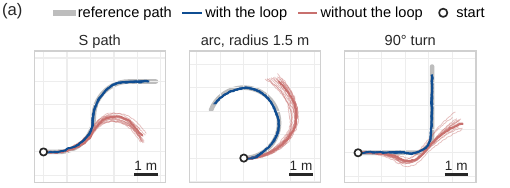}\\[2pt]
    \includegraphics[width=3.4in]{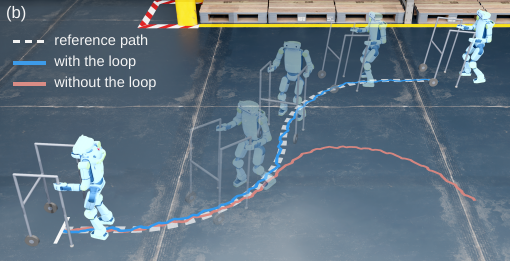}
    \caption{One drag-trained policy pulling the rigidly grasped 5\,kg frame along three paths for 20\,s. (a) Frame center from above in 16 trials (thin) and the median trial (bold). With the feedback loop, the robot steers toward the path. Without it, the turn rate follows the path's curvature. (b) The S-shaped path from the white bar, with poses every 5\,s from one
    trial with the loop.}
    \label{fig:paths}
\end{figure}

\textbf{Feedback restores heading for every policy, but speed on a heavy frame also needs training with hand loads.} We next closed a loop around the unchanged policy. A proportional-integral term on
the pelvis speed raises the backward command, and a proportional term on the heading sets the turning
command. The backward command is limited to 0.6\,m/s, twice the target. We chose the gains once, on a
friction-type hand load, and used them for every variant and seed. On the 2.5 and 5\,kg frames, with either
grasp, every policy walks at 0.99 to 1.01 of the target. Mean heading drift stays below 4$^\circ$,
against up to 62$^\circ$ without the loop. Heavier frames separate the policies. On the
rigidly grasped 10\,kg frame, the no-load variant reaches 0.41 with the
command at its limit throughout, while both variants trained with hand loads reach the target. Here the kind of training load no longer matters.
The heading is held for every policy, including the no-load variant, with a drift below 3$^\circ$. With an added
term that steers toward a path, the robot also pulls 2.5 and 5\,kg frames along arcs, an S-shaped path, and a
90$^\circ$ turn in 20\,s runs (Fig.~\ref{fig:paths}). For the two variants tested (no-load and drag-trained), the frame's mean distance from
the path stays below 0.06\,m with the rigid and 0.13\,m with the ball-joint grasp.

\section{Conclusion and Future Work}
We studied a humanoid pulling a wheeled frame, changing one ingredient at a time. In simulation, the grasp
posture alone stopped a velocity policy from walking backward, and fine-tuning for that posture restored
backward walking. The frame acted like a drag on the hands, and randomly directed forces did not slow
the robot. Without feedback, training with drag loads recovered part of the lost speed with a rigid grasp, more consistently
than training with constant forces. With feedback on the velocity command, every policy kept its heading and reached the
commanded speed on light frames. On the rigidly grasped 10\,kg frame every policy still kept its heading, but only those
trained with hand loads, drag or constant, reached the commanded speed.

These results come from one robot, one policy family, and one frame, and they depend on how the grasp is modeled.
The rigid grasp lets the hand twist the frame with any torque, while a real gripper can hold only a limited one. The ball-joint grasp
lets the frame pivot freely at the hand. A real grasp lies between the two. Modeling the gripper's fingers closing on the
frame, to see which is closer, is left for future work. Changing the velocity command is not always enough, as the no-load variant on the 10\,kg frame showed.
In all our tests the arms were commanded to hold one posture, whatever the load. A natural next step is to let the arms adapt
to the load together with the legs, with the object in the training loop. Open directions include pushing, sideways motion,
more complex manipulation, and studying when the feedback loop converges. Building on these simulation results, we plan to test
the policies on the real Sprout hardware.

\balance
\bibliographystyle{IEEEtran}
\bibliography{refs}

\end{document}